\documentclass[10pt,twocolumn,letterpaper]{article}
\usepackage{cvpr}

\usepackage{graphicx}
\usepackage{booktabs}
\usepackage{amsmath}
\usepackage{multirow}
\definecolor{cvprblue}{rgb}{0.21,0.49,0.74}
\usepackage[pagebackref,breaklinks,colorlinks,allcolors=cvprblue]{hyperref}

\def\confName{CVPR}
\def\confYear{2027}

\title{AvatarSR: One-Step DiT for Real-Time Real-World Video Super-Resolution of Audio-Driven Talking Heads}
\author{%
  Lang Tian\\
  JD Technology, JD\\
  {\tt\small 1253308822@qq.com}
  \and
  Yingping Cui\\
  China Mobile Research Institute\\
  {\tt\small cuiyingping@chinamobile.com}
}

\begin{document}
\maketitle
\begin{abstract}
Recently, significant progress has been made in video super-resolution (VSR) based on Diffusion Transformer (DiT) architectures. In audio-driven "talking-head" videos, the precise reconstruction of fine facial structures is crucial; however, conventional video super-resolution methods often leave the mouth and teeth regions appearing blurry. In this paper, we introduce AvatarSR, a streaming video restoration framework based on a single-step diffusion model. It enhances video resolution while maintaining the stability of the teeth region, without introducing artifacts or degradation. This approach effectively restores blurred lip and teeth details without the need for face detection, facial cropping, or image compositing. The training process consists of two stages: "latent trajectory learning" followed by "pixel-space refinement." Extensive experiments demonstrate that AvatarSR achieves state-of-the-art performance on both synthetic datasets and real-world benchmarks, while offering superior inference efficiency compared to specialized face-restoration models.
\end{abstract}

\section{Introduction}
\label{sec:intro}

Audio-driven talking-head systems place the face at the center of viewers' attention. Yet in low-resolution or compressed video, the mouth and teeth occupy only a small part of the frame and can lose the boundaries needed to convey fine appearance. Video super-resolution (VSR) must recover these structures while using temporal evidence to keep facial appearance coherent across frames. Real-world VSR must also handle degradations that are not captured by a single synthetic downsampling operation~\cite{wang2019edvr,chan2022basicvsrpp,chan2022realbasic,zhang2024realviformer}. This motivates a restoration method for talking-head video that improves facial detail without treating the face as an independent image or altering the surrounding scene.

VSR methods exploit information across frames through motion compensation, recurrence, alignment, and transformer-based aggregation~\cite{kappeler2016vsr,sajjadi2018frvsr,wang2019edvr,chan2022basicvsrpp,liang2024vrt}. Adversarial methods have also explored perceptual objectives and temporal coherence for video restoration~\cite{chu2020tecogan,wang2019spatialganloss}. Diffusion models bring generative priors to image restoration~\cite{saharia2022sr3,wang2024stablesr,lin2024diffbir}, while video diffusion methods extend restoration to temporal inputs~\cite{zhou2024upscalevideo,chen2024sateco}. Recent systems investigate one-step or streaming inference, including DOVE, FastVR, and FlashVSR; SeedVR studies video restoration with a diffusion transformer, and PatchVSR explores patch-wise video diffusion~\cite{chen2025dove,chen2026fastvr,zhuang2025flashvsr,wang2025seedvr,du2025patchvsr}. These works establish several complementary design directions, but their architectures and evaluation protocols differ.

Image-based face restoration methods, including GPEN, GFPGAN, CodeFormer, and diffusion-prior approaches, target facial appearance in individual images~\cite{yang2021gpen,wang2021gfpgan,zhou2022codeformer,chen2024faceprior}. Applying a separate face-restoration stage to video would add detection, cropping, and compositing to the pipeline, while an image-level formulation alone does not specify how appearance should evolve across frames. AvatarSR addresses the video restoration problem in the domain of audio-driven talking heads, but it operates on video frames only. Its goal is to reconstruct visual detail within the same full-frame path used for the face and the surrounding scene.

This setting raises three related challenges. First, fine mouth and tooth structures are difficult to infer when blur, compression, or low resolution removes their local boundaries; sharpening alone can make uncertain structure look more pronounced without establishing that it is correct. Second, facial details must be processed over time, while streaming inference limits access to future frames and requires chunked execution. A method must therefore balance local reconstruction with the temporal context available at each chunk. Third, a one-step model has a single latent update at inference, so its reconstruction path must recover useful detail without relying on repeated sampling or a separate face-specific pass. These constraints motivate a full-frame model with explicit temporal context and a training objective that refines both latent and decoded predictions.

We present AvatarSR, a streaming video super-resolution framework built on a one-step causal diffusion transformer (DiT). A lightweight VAE encodes the input video, and a window-causal DiT processes the latent sequence in chunks with bounded history before a lightweight decoder reconstructs the full frames. The same inference path handles facial regions and surrounding content, without face detection, cropped-face enhancement, or a compositing stage. Training proceeds in two stages: latent-trajectory learning followed by pixel-space refinement. Figure~\ref{fig:overview} summarizes the inference and training pipelines; Section~\ref{sec:method} describes the architecture and objectives. The model uses visual frames only, which keeps the contribution focused on video super-resolution.

Our contributions are threefold:
\begin{itemize}
    \item We present AvatarSR, a one-step causal DiT framework for streaming, full-frame super-resolution of audio-driven talking-head video, with no face-specific inference branch (Section~\ref{sec:method}).
    \item We describe its window-causal latent inference path and two-stage training procedure, which combines latent-trajectory learning with pixel-space refinement (Section~\ref{sec:method}).
    \item We evaluated AvatarSR on video super-resolution benchmarks using both reference-based and reference-free image quality metrics. AvatarSR achieves state-of-the-art (SOTA) performance across all methods included in our comparisons. (Section~\ref{sec:experiments}). To the best of our knowledge, AvatarSR is the first DiT-based (Diffusion Transformer-based) video super-resolution algorithm suitable for industrial-scale applications.
\end{itemize}

\section{Related Work}
\label{sec:related}

\subsection{GAN-Based Video Super-Resolution}
\paragraph{Perceptual objectives and temporal coherence.} Adversarial learning has been used to model perceptual properties that pixelwise reconstruction losses may not capture. TecoGAN studies temporal self-supervision for GAN-based video generation and includes video super-resolution among its applications; its temporal adversarial objective and Ping-Pong loss target coherence over time~\cite{chu2020tecogan}. Wang et al. study spatially adaptive losses for GAN-based VSR, allowing the objective to vary across the image~\cite{wang2019spatialganloss}. These works address complementary aspects of video restoration: temporal behavior and spatially varying perceptual supervision. They motivate evaluating both local appearance and sequence-level consistency, but do not by themselves quantify the reconstruction of lips or teeth in talking-head video.

\subsection{Diffusion and DiT-Based Video Super-Resolution}
\paragraph{Diffusion priors for restoration.} Image restoration methods such as SR3, StableSR, and DiffBIR use diffusion models for super-resolution or blind restoration~\cite{saharia2022sr3,wang2024stablesr,lin2024diffbir}. Video restoration extends generative priors to temporal inputs. Upscale-A-Video studies temporal-consistent diffusion for real-world VSR, while SATeCo addresses spatial adaptation and temporal coherence through feature adaptation and alignment~\cite{zhou2024upscalevideo,chen2024sateco}. VSRDiff also studies inter-frame temporal coherence in diffusion-based VSR~\cite{liu2025vsrdiff}. Together, these works show that video diffusion must account for temporal information within restoration rather than applying an image model independently to each frame. Their model designs differ, including whether temporal cues are incorporated through feature alignment or through the denoising architecture.

\paragraph{Diffusion transformers and efficient inference.} SeedVR uses a diffusion transformer for generic video restoration~\cite{wang2025seedvr}. DOVE studies one-step diffusion for real-world VSR, whereas FastVR combines one-step diffusion with streaming video restoration~\cite{chen2025dove,chen2026fastvr}. FlashVSR targets real-time diffusion-based streaming VSR, and PatchVSR studies patch-wise super-resolution for video diffusion~\cite{zhuang2025flashvsr,du2025patchvsr}. These terms describe different system properties. AvatarSR combines a one-step causal DiT with window-causal latent processing and a lightweight VAE. The available comparison sheet reports its quality metrics but no protocol-matched runtime comparison with these methods.

\subsection{Temporal VSR and Facial Detail in Real-World Video}
\paragraph{Temporal propagation and alignment.} Early VSR methods use motion compensation, recurrence, and neighboring frames to recover details that are missing from an individual input frame. Convolutional VSR, VESPCN, FRVSR, and bidirectional recurrent methods represent these complementary formulations~\cite{kappeler2016vsr,caballero2017vespcn,sajjadi2018frvsr,huang2018bidirectional}; Deep Draft-Ensemble Learning and Task-Oriented Flow provide additional early video-restoration contexts~\cite{liao2015draftensemble,xue2019toflow}. Later methods study recurrent back-projection, latent propagation, structure-detail separation, deformable alignment, and multi-frame correspondence~\cite{haris2019rbpn,fuoli2019rlsp,isobe2020rsdn,wang2019edvr,tian2020tdan,li2020mucan,chan2021basicvsr,chan2022basicvsrpp}. Space-time models address spatial reconstruction alongside temporal-resolution changes~\cite{xiang2020zooming,xiao2021spacedistill,xiao2020temporalprofiles,xu2021tmn}, while RSTT, VRT, RVRT, and space-time neural-operator methods explore transformer or operator-based video restoration~\cite{geng2022rstt,liang2024vrt,liang2022rvrt,zhang2025stvson}. AvatarSR uses window-causal attention to restrict the temporal context available to each latent chunk. This is a distinct design choice from explicit optical-flow alignment or recurrent propagation.

\paragraph{Real-world degradation and facial restoration.} Real-world VSR addresses mixtures of degradations beyond a single synthetic downsampling process. The NTIRE challenge, RealBasicVSR, and RealViformer provide representative evaluation and modeling contexts for real-world video restoration~\cite{nah2019ntire,chan2022realbasic,zhang2024realviformer}. A related line of work restores facial appearance in individual images: GPEN, GFPGAN, CodeFormer, and diffusion-prior methods use learned facial priors for blind face restoration~\cite{yang2021gpen,wang2021gfpgan,zhou2022codeformer,chen2024faceprior}. These methods are relevant to fine facial appearance, but image-level restoration alone does not establish temporal consistency in video. AvatarSR instead processes the face and surrounding scene in the same full-frame video pass, without a separate face-detection, cropping, or compositing stage.

\paragraph{Evaluation measures.} VSR studies report metrics with different scopes. PSNR and SSIM provide full-reference measures~\cite{wang2004ssim}; NIQE, MUSIQ, MANIQA, and CLIP-IQA provide no-reference or learned perceptual assessments~\cite{chen2013niqe,ke2021musiq,yang2022maniqa,wang2023clipiqa}. LPIPS and DISTS compare deep perceptual features~\cite{zhang2018lpips,ding2020dists}, while the AvatarSR comparison also reports DOVER as a video-quality score. These measures capture different aspects of output quality.

\section{Method}
\label{sec:method}

\subsection{System Overview}
 AvatarSR applies a causal diffusion transformer (DiT) to video super-resolution of audio-driven talking heads. At inference, a lightweight variational autoencoder (VAE) encodes the low-quality (LQ) video, the DiT restores latent chunks with window-causal attention, and a lightweight decoder reconstructs the full-resolution frames. Each chunk is denoised with a single model evaluation at the selected target timestep. Low-quality frames also condition the decoder at multiple feature scales. The same full-frame path processes the face and its surroundings; inference does not detect or crop faces and does not use a separate compositing stage. 

\begin{figure*}[t]
  \centering
\includegraphics[width=\textwidth]{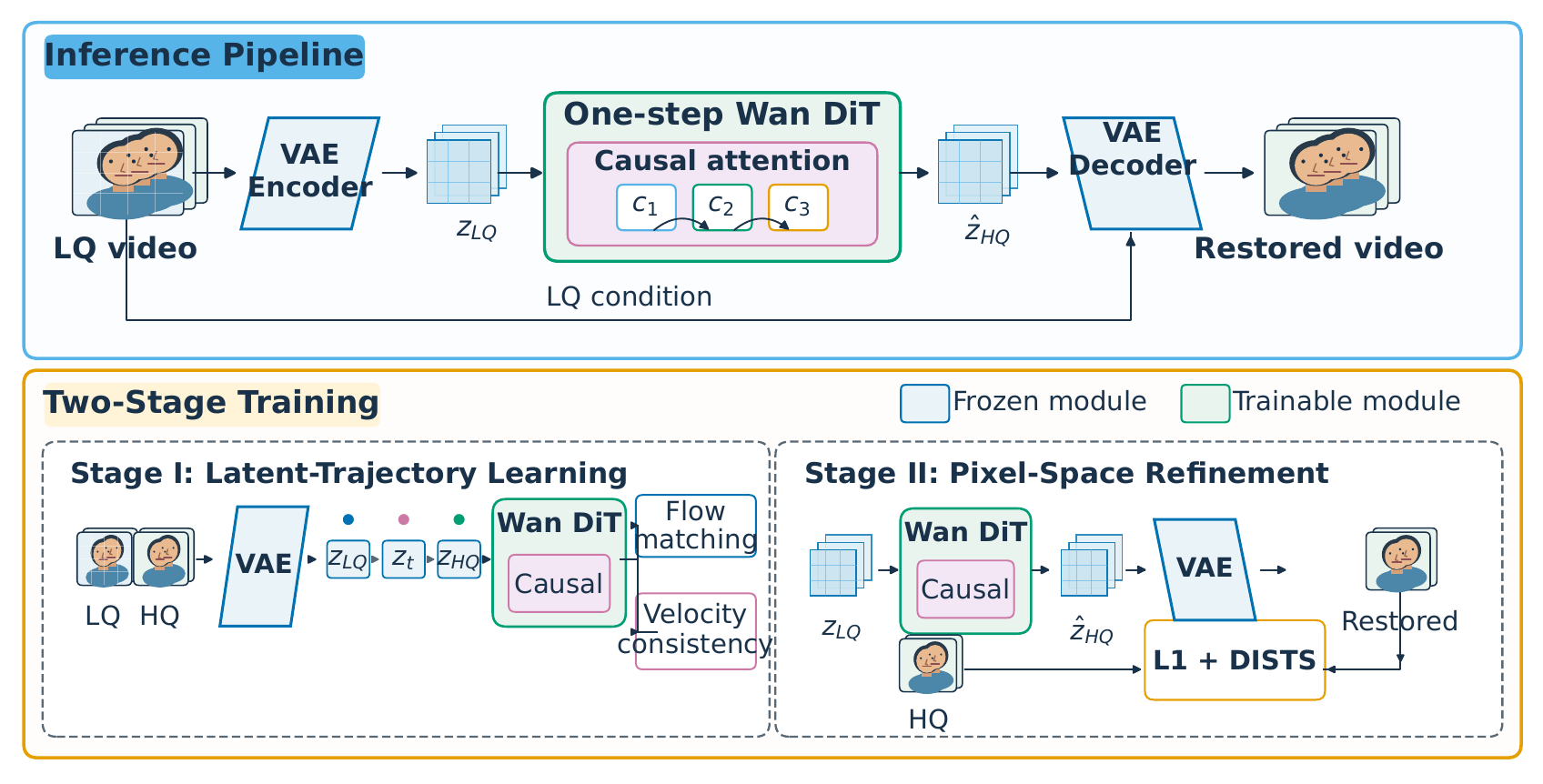}
  \caption{AvatarSR restores facial and background content through the same full-frame path, using a one-step causal DiT. Top: the inference path uses a lightweight VAE to encode LQ input and an LQ-conditioned decoder to reconstruct video. Bottom: training uses a frozen Wan VAE; Stage I applies flow-matching and velocity-consistency losses, and Stage II applies pixel $L_1$ and DISTS losses to decoded frames. HQ denotes high-quality video.}
  \label{fig:overview}
\end{figure*}

Training and inference use different VAE paths. The training pipeline encodes paired LQ and high-quality (HQ) clips with the frozen Wan VAE and decodes pixel-supervised predictions with its frozen decoder. The deployed inference pipeline instead uses a lightweight streaming VAE. During Stage II, HYPIR is applied online to the HQ supervision frames before the pixel-space refinement loss is computed; the paired LQ clip remains the input to AvatarSR. Figure~\ref{fig:overview} summarizes the inference path and two-stage training procedure.

\subsection{Model Architecture}
\paragraph{Lightweight VAE.} The inference VAE maps each input clip to a 48-channel latent representation with a spatial compression factor of $16\times$; its temporal pooling groups four input frames per latent step. The DiT further patchifies the spatial latent grid by a factor of two. During streaming inference, the encoder and decoder maintain temporal state across chunks. The decoder combines restored latents with features from the LQ frames at multiple scales, so the reconstruction is conditioned on both the predicted latent and the observed input. 

\paragraph{Window-causal DiT.} Let $Z^{\mathrm{LQ}}$ denote the latent sequence from the input video. AvatarSR initializes the restoration state with $Z^{\mathrm{LQ}}$ and predicts a velocity at the selected target timestep $\tau$. A single scheduler update produces the restored latent. The DiT uses a fixed empty-prompt embedding; it receives visual latents and does not use audio features.

To support streaming, we divide the latent sequence into an initial chunk and subsequent chunks. Let $C$ be the subsequent chunk size, $W$ the attention-window size, and $a_i$ and $b_i$ the start and exclusive end of the chunk containing latent position $i$. Define the history budget as $H=(W-1)C$. The temporal attention mask is
\begin{equation}
 M_{ij}=\begin{cases}
 1, & \max(0,a_i-H)\leq j < b_i,\\
 0, & \text{otherwise}.
 \end{cases}
 \label{eq:window-causal-mask}
\end{equation}
Thus, positions within the current chunk attend bidirectionally to one another, while each chunk can access only a bounded history before its start. The attention is causal across chunks, rather than strictly causal within every chunk. During inference, chunks are processed sequentially and each DiT layer retains a key--value (KV) cache only up to the configured history budget. For fixed chunk and window sizes, this bounds the temporal context stored as video length grows. The example configuration $(3,3,2)$ uses an initial chunk of three latents, subsequent chunks of three latents, and a three-latent history

\subsection{Two-Stage Latent--Pixel Training}
The DiT is optimized in two stages with the Wan VAE encoder and decoder frozen. Stage I supervises a continuous LQ-to-HQ trajectory in latent space and regularizes velocity predictions along model-induced updates. Stage II applies pixel-space losses to the decoded result of the same one-step prediction. This separates trajectory learning from refinement under the decoder used during training. 

\paragraph{Stage I: Latent-trajectory learning.} Given paired LQ and HQ clips, the frozen Wan VAE produces latents $Z^{\mathrm{LQ}}$ and $Z^{\mathrm{HQ}}$. Let $\sigma_\tau$ be the scheduler noise level associated with the configured VSR target timestep, and let $\sigma$ be the noise level at a sampled training timestep $t$. We set $w=\sigma/\sigma_\tau$ and form an intermediate latent and its target velocity as
\begin{equation}
 Z_t=(1-w)Z^{\mathrm{HQ}}+wZ^{\mathrm{LQ}}, \qquad
 V^*=\frac{Z^{\mathrm{LQ}}-Z^{\mathrm{HQ}}}{\sigma_\tau}.
 \label{eq:trajectory}
\end{equation}
The flow-matching objective minimizes the mean-squared error between the predicted velocity $V_\theta(Z_t,t)$ and $V^*$. The implementation can reweight the first chunk, which has no preceding latent history, and normalizes the per-frame weights before computing the loss.

Flow matching supervises states on the reference trajectory, whereas inference advances the latent using the model prediction. To encourage consistency after such an update, the training code samples a later scheduler state $t_2$ with noise level $\sigma_2$ and propagates the current latent using the predicted velocity:
\begin{equation}
\begin{aligned}
 V_t &= V_\theta(Z_t,t),\qquad
 \widehat Z_{t_2}=Z_t+(\sigma_2-\sigma)V_t,\\
 \overline V_{t_2} &= \operatorname{stopgrad}\!\left[V_\theta(\widehat Z_{t_2},t_2)\right],\\
 \mathcal{L}_{\mathrm{cons}} &= \left\|V_t-\overline V_{t_2}\right\|_2^2.
\end{aligned}
 \label{eq:consistency}
\end{equation}
The Stage-I objective is $\mathcal{L}_{\mathrm{flow}}+\lambda_{\mathrm{cons}}\mathcal{L}_{\mathrm{cons}}$. In the checked-in example configuration, the target timestep is 399, the consistency weight is 1, and the first-chunk loss weight is 2; these values are not confirmed settings for the reported run.

\paragraph{Stage II: HYPIR-enhanced target refinement.} We apply HYPIR online to the HQ target frames during Stage II to construct facially enhanced supervision. The data pipeline first forms the aligned LQ/HQ pair through video degradation, then applies HYPIR frame by frame to the HQ target while retaining the paired LQ clip as the model input. If enhancement changes the spatial dimensions, the target is resized back to the training resolution before computing the loss. Let $X^{\mathrm{HQ}}_{\mathrm{HYPIR}}=\mathcal{H}(X^{\mathrm{HQ}})$ denote the resulting target, where $\mathcal{H}$ is the HYPIR enhancement operation. HYPIR runs as a target-generation step; it is not part of the AvatarSR inference path and is not jointly optimized with the DiT. This training signal is intended to teach the full-frame restoration model to produce enhanced facial detail from the corresponding LQ video, rather than requiring a separate mouth- or teeth-crop super-resolution input.

Starting from the LQ latent at the target timestep, the DiT makes the same single-step prediction used at inference:
\begin{equation}
 \widehat Z^{\mathrm{HQ}}=Z^{\mathrm{LQ}}-\sigma_\tau V_\theta(Z^{\mathrm{LQ}},\tau), \qquad
 \widehat X^{\mathrm{HQ}}=D_{\mathrm{Wan}}(\widehat Z^{\mathrm{HQ}}),
 \label{eq:decode}
\end{equation}
where $D_{\mathrm{Wan}}$ is the frozen Wan VAE decoder. The pixel objective compares the decoded prediction with the HYPIR-enhanced HQ target using an $L_1$ reconstruction term and DISTS~\cite{ding2020dists}:
\begin{equation}
 \mathcal{L}_{\mathrm{pix}}=\lambda_1\mathcal{L}_1(\widehat X^{\mathrm{HQ}},X^{\mathrm{HQ}}_{\mathrm{HYPIR}})+\lambda_D\mathcal{L}_{\mathrm{DISTS}}(\widehat X^{\mathrm{HQ}},X^{\mathrm{HQ}}_{\mathrm{HYPIR}}).
 \label{eq:pixel-loss}
\end{equation}
The decoder weights remain fixed while gradients pass through the decoder to update the DiT. The implementation averages DISTS over frames in the selected temporal window. The checked-in Stage-II example uses a five-latent window and unit weights for these two losses.

\begin{table*}[t]
\centering
\caption{Training values from the checked-in example configurations. These examples are not confirmed settings for AvatarSR.}
\label{tab:example-config}
\footnotesize
\setlength{\tabcolsep}{2pt}
\begin{tabular*}{\textwidth}{@{\extracolsep{\fill}}p{0.07\textwidth}p{0.14\textwidth}p{0.18\textwidth}p{0.37\textwidth}p{0.12\textwidth}}
\toprule
Stage & Clip and resolution & Optimizer example & Objective example & Configuration boundary \\
\midrule
Stage I & 45 frames; $1024\times1024$ & Learning rate $2\times10^{-5}$; 2 epochs & Target timestep 399; consistency weight 1; causal sizes $(3,3,2)$; first-chunk weight 2 & Example YAML only \\
Stage II & 17 frames; $1024\times1024$ & Learning rate $10^{-5}$; weight decay $10^{-3}$; 2 epochs & Pixel $L_1=1$; DISTS $=1$; latent window 5; frame-GAN weight 0.05 & Example YAML only \\
\bottomrule
\end{tabular*}
\end{table*}

\begin{table}[t]
\centering
\caption{Representative ranges in the training degradation example. They are not confirmed AvatarSR settings.}
\label{tab:degradations}
\small
\begin{tabular}{p{0.25\columnwidth}p{0.63\columnwidth}}
\toprule
Operation & Example parameters \\
\midrule
Blur & Kernel sizes 7--21; isotropic, anisotropic, generalized, plateau, or sinc kernels \\
Resize & Scale ranges 0.3--1.5 across configured stages; bilinear, area, or bicubic interpolation \\
Noise & Gaussian $\sigma=0.05$--5; Poisson scale 0.02--1 across example stages \\
Image/video coding & JPEG quality 50--95; MPEG/H.264/H.265 CRF 12--35 across configured stages \\
Temporal corruption & Probability 0.02; repeat, drop-and-pad, or interpolation with corruption ratio 0.1--0.3 \\
\bottomrule
\end{tabular}
\end{table}

\section{Experiments}
\label{sec:experiments}

\subsection{Implementation Details}
\paragraph{Training.} AvatarSR follows a two-stage training strategy. Stage I learns a latent-space restoration trajectory and regularizes the predicted velocity along model-induced updates. Training pairs are formed by degrading high-quality video clips to obtain the LQ input. In Stage II, HYPIR is applied online to the HQ target frames, and the DiT is refined with pixel-space $L_1$ and DISTS supervision. The paired degraded LQ video remains the model input, while HYPIR is used only to construct training targets.

To model the complex degradations encountered in real-world video, we synthesize paired LQ/HQ clips with a RealBasicVSR-style high-order degradation pipeline~\cite{chan2022realbasic}. Starting from an HQ clip, the pipeline applies two successive stochastic spatial-degradation stages to the LQ sequence. Each stage samples blur, resizing, Gaussian or Poisson noise, JPEG compression, and video compression; the order of operations may be shuffled. The degraded sequence is then returned to the source resolution and passed through a final resize, sinc blur, and video-compression stage. Finally, temporal perturbations, including frame repetition, frame dropping with padding, or interpolation, are applied synchronously to the LQ input and its HQ target to preserve paired supervision. 

\paragraph{Inference.} AvatarSR processes full video frames using a one-step causal DiT and windowed temporal attention. The same path handles facial regions and the surrounding scene; it requires no separate mouth or tooth crop, face-specific super-resolution pass, or compositing stage. We run AvatarSR on NVIDIA H200 hardware, where it supports real-time video inference. Quantitative throughput and memory measurements are presented in Section~\ref{sec:efficiency}.

\subsection{Evaluation Benchmarks and Metrics}
We evaluate AvatarSR on three benchmarks: UDM10, SPMCS, and YouHQ40. For AvatarSR, we report PSNR, SSIM, LPIPS, CLIP-IQA, MUSIQ, MANIQA, NIQE, and DOVER.  Higher values indicate better performance for PSNR, SSIM, CLIP-IQA, MUSIQ, MANIQA, and DOVER; lower values indicate better performance for LPIPS and NIQE.

We compare against STAR, SeedVR, Vivid-VR, DOVE, SATB-VR, SeedVR2, FlashVSR-Tiny, FlashVSR-Full, and FastVR. Tables~\ref{tab:fastvr-synthetic} and~\ref{tab:fastvr-realworld} summarize the published synthetic and real-world results for these methods. An AvatarSR column is included; entries are left blank when a result from the same evaluation protocol is unavailable. AvatarSR measurements on UDM10, SPMCS, and YouHQ40 are presented separately in Table~\ref{tab:avatarsr-results}.

\begin{table*}[t]
\centering
\caption{Published synthetic-benchmark results for the selected baselines~\cite{chen2026fastvr}. AvatarSR entries are left blank where no result under the same protocol is available. Higher is better for PSNR and SSIM; lower is better for LPIPS.}
\label{tab:fastvr-synthetic}
\scriptsize
\setlength{\tabcolsep}{2pt}
\begin{tabular*}{\textwidth}{@{\extracolsep{\fill}}llrrrrrrrrrr}
\toprule
Dataset & Metric & STAR & SeedVR & Vivid-VR & DOVE & SATB-VR & SeedVR2 & FlashVSR-T & FlashVSR-F & FastVR & AvatarSR \\
\midrule
SPMCS & PSNR $\uparrow$ & 24.18 & 24.08 & 21.73 & 24.80 & 24.18 & 26.07 & 23.57 & 23.44 & 23.50 & 24.48 \\
 & SSIM $\uparrow$ & 0.720 & 0.689 & 0.604 & 0.754 & 0.707 & 0.777 & 0.675 & 0.670 & 0.662 & 0.708 \\
 & LPIPS $\downarrow$ & 0.301 & 0.263 & 0.278 & 0.168 & 0.197 & 0.191 & 0.223 & 0.226 & 0.221 & 0.203 \\
 & CLIP-IQA $\uparrow$ & 0.254 & 0.347 & 0.483 & 0.410 & 0.514 & 0.325 & 0.512 & 0.571 & 0.586 & 0.63 \\
 & MUSIQ $\uparrow$ & 30.62 & 56.99 & 70.03 & 63.29 & 67.82 & 53.23 & 66.27 & 67.91 & 71.23 & 75.44 \\
 & MANIQA $\uparrow$ & 0.229 & 0.315 & 0.410 & 0.346 & 0.384 & 0.305 & 0.361 & 0.381 & 0.400 & 0.619 \\
\midrule
UDM10 & PSNR $\uparrow$ & 27.29 & 27.80 & 24.54 & 30.53 & 28.67 & 29.04 & 26.82 & 26.36 & 28.76 & 29.88 \\
 & SSIM $\uparrow$ & 0.855 & 0.848 & 0.761 & 0.894 & 0.859 & 0.884 & 0.806 & 0.797 & 0.842 & 0.901 \\
 & LPIPS $\downarrow$ & 0.167 & 0.148 & 0.243 & 0.101 & 0.150 & 0.117 & 0.172 & 0.182 & 0.154 & 0.134 \\
  & CLIP-IQA $\uparrow$ & 0.289 & 0.273 & 0.426 & 0.340 & 0.507 & 0.272 & 0.494 & 0.556 & 0.568 & 0.63 \\
 & MUSIQ $\uparrow$ & 45.38 & 50.29 & 64.71 & 55.17 & 65.83 & 48.91 & 62.49 & 65.07 & 67.50 & 73.63 \\
 & MANIQA $\uparrow$ & 0.260 & 0.264 & 0.359 & 0.296 & 0.381 & 0.262 & 0.341 & 0.364 & 0.381 & 0.476 \\
\midrule
YouHQ40 & PSNR $\uparrow$ & 22.92 & 22.46 & 21.31 & 24.10 & 23.67 & 24.00 & 22.77 & 22.56 & 23.10 & 24.89 \\
 & SSIM $\uparrow$ & 0.657 & 0.621 & 0.579 & 0.688 & 0.657 & 0.693 & 0.608 & 0.602 & 0.621 & 0.754 \\
 & LPIPS $\downarrow$ & 0.433 & 0.240 & 0.357 & 0.283 & 0.281 & 0.185 & 0.300 & 0.290 & 0.271 & 0.174 \\
 & CLIP-IQA $\uparrow$ & 0.279 & 0.360 & 0.447 & 0.356 & 0.486 & 0.336 & 0.527 & 0.590 & 0.620 & 0.706 \\
 & MUSIQ $\uparrow$ & 36.36 & 61.91 & 70.55 & 60.65 & 67.91 & 59.34 & 66.87 & 69.62 & 72.91 & 75.84 \\
 & MANIQA $\uparrow$ & 0.240 & 0.315 & 0.372 & 0.304 & 0.354 & 0.314 & 0.347 & 0.367 & 0.380 & 0.369 \\
\bottomrule
\end{tabular*}
\end{table*}

\subsection{Quantitative Results}
Table~\ref{tab:avatarsr-results} presents AvatarSR scores across the three evaluated benchmarks. Full-reference fidelity varies by dataset: PSNR is 25.41 on UDM10, 20.84 on SPMCS, and 25.52 on YouHQ40, with corresponding SSIM values of 0.793, 0.60, and 0.8161. The perceptual measures provide complementary evidence. AvatarSR obtains MUSIQ scores of 73.64, 75.44, and 72.34 on UDM10, SPMCS, and YouHQ40, respectively; the corresponding MANIQA scores are 0.476, 0.619, and 0.369, and the NIQE scores are 4.15, 4.78, and 4.21. The published baselines in Tables~\ref{tab:fastvr-synthetic} and~\ref{tab:fastvr-realworld} show similar metric-dependent variation: DOVE or SeedVR2 leads several full-reference comparisons on synthetic data, while the leading method on real-world data depends on the metric and benchmark. For example, the highest DOVER score on UGC50 is reported for Vivid-VR, whereas FastVR reports the highest MUSIQ and CLIP-IQA values on that benchmark. These complementary rankings motivate a multi-metric evaluation rather than a single aggregate score. The full-frame metrics do not isolate mouth or tooth reconstruction, so we make no region-specific quantitative claim.

\subsection{Inference Efficiency and Full-Frame Processing}
\label{sec:efficiency}
AvatarSR supports real-time video inference on NVIDIA H200 hardware. For comparison, prior work reports throughput and peak memory for 120-frame, 1080p inference on an NVIDIA H20, with model loading and file I/O excluded~\cite{chen2026fastvr}. Because these measurements use different hardware and setups, they provide context rather than a direct speed ranking. AvatarSR throughput and peak-memory measurements are not reported in Table~\ref{tab:speed-memory}.

\begin{table}[t]
\centering
\caption{Published throughput and peak GPU memory for 120-frame, 1080p inference on an NVIDIA H20~\cite{chen2026fastvr}. AvatarSR is listed on H200}
\label{tab:speed-memory}
\scriptsize
\setlength{\tabcolsep}{3pt}
\begin{tabular}{lcrr}
\toprule
Method & GPU & FPS $\uparrow$ & Peak memory (GB) $\downarrow$ \\
\midrule
FastVR & H20 & 11.00 & 21.96 \\
FlashVSR-Tiny & H20 & 5.30 & 24.49 \\
FlashVSR-Full & H20 & 2.37 & 46.68 \\
SeedVR2-7B & H20 & 0.79 & 83.74 \\
DOVE & H20 & 0.43 & 40.90 \\
SATB-VR & H20 & 0.36 & 40.25 \\
AvatarSR & H200 & 26.32 & 19.26 \\
\bottomrule
\end{tabular}
\end{table}

The full-frame inference path processes facial regions together with the surrounding scene and does not require a dedicated mouth- or teeth-crop restoration branch. The available metrics do not separately quantify facial-region fidelity or temporal stability. A region-level evaluation can complement the full-frame benchmark results without changing the inference design.

\section{Discussion}
\label{sec:discussion}

We propose AvatarSR, a single-step causal Diffusion Transformer (DiT) designed for real-time, audio-driven super-resolution of facial videos. The model employs a window-causal, full-frame inference approach, enabling the simultaneous processing of the facial region and its surrounding context without the need for separate cropping or inpainting of specific areas like the mouth or teeth. During training, we integrate latent-trajectory learning with pixel-space refinement, guided by high-quality (HQ) targets enhanced via HYPIR. AvatarSR achieves state-of-the-art (SOTA) performance on classic benchmarks for video super-resolution and supports real-time inference on NVIDIA H200 hardware. These findings underscore the significant potential of "enhanced-target supervision" and "full-frame restoration" in the context of facial video processing.
{
    \small
    \bibliographystyle{ieeenat_fullname}
    \bibliography{main}

@inproceedings{chan2022basicvsrpp,
  author    = {Kelvin C. K. Chan and Shangchen Zhou and Xiangyu Xu and Chen Change Loy},
  title     = {{BasicVSR++}: Improving Video Super-Resolution with Enhanced Propagation and Alignment},
  booktitle = {Proceedings of the IEEE/CVF Conference on Computer Vision and Pattern Recognition},
  year      = {2022},
  doi       = {10.1109/CVPR52688.2022.00588}
}

@article{liang2024vrt,
  author  = {Jingyun Liang and Jiezhang Cao and Yuchen Fan and Kai Zhang and Rakesh Ranjan and Yawei Li and Radu Timofte and Luc {Van Gool}},
  title   = {{VRT}: A Video Restoration Transformer},
  journal = {IEEE Transactions on Image Processing},
  year    = {2024},
  doi     = {10.1109/TIP.2024.3372454}
}

@inproceedings{liang2022rvrt,
  author    = {Jingyun Liang and Yuchen Fan and Xiaoyu Xiang and Rakesh Ranjan and Eddy Ilg and Simon Green and Jiezhang Cao and Kai Zhang and Radu Timofte and Luc V. Gool},
  title     = {Recurrent Video Restoration Transformer with Guided Deformable Attention},
  booktitle = {Advances in Neural Information Processing Systems},
  year      = {2022},
  doi       = {10.52202/068431-0028}
}

@article{saharia2022sr3,
  author  = {Chitwan Saharia and Jonathan Ho and William Chan and Tim Salimans and David J. Fleet and Mohammad Norouzi},
  title   = {Image Super-Resolution via Iterative Refinement},
  journal = {IEEE Transactions on Pattern Analysis and Machine Intelligence},
  year    = {2022},
  doi     = {10.1109/TPAMI.2022.3204461}
}

@inproceedings{zhou2024upscalevideo,
  author    = {Shangchen Zhou and Peiqing Yang and Jianyi Wang and Yihang Luo and Chen Change Loy},
  title     = {{Upscale-A-Video}: Temporal-Consistent Diffusion Model for Real-World Video Super-Resolution},
  booktitle = {Proceedings of the IEEE/CVF Conference on Computer Vision and Pattern Recognition},
  year      = {2024},
  doi       = {10.1109/CVPR52733.2024.00245}
}

@inproceedings{wang2025seedvr,
  author    = {Jianyi Wang and Zhijie Lin and Meng Wei and Yang Zhao and Ceyuan Yang and Chen Change Loy and Lu Jiang},
  title     = {{SeedVR}: Seeding Infinity in Diffusion Transformer Towards Generic Video Restoration},
  booktitle = {Proceedings of the IEEE/CVF Conference on Computer Vision and Pattern Recognition},
  year      = {2025},
  doi       = {10.1109/CVPR52734.2025.00207}
}

@misc{chen2026fastvr,
  author        = {Xiaoxu Chen and Qin Yang and Haoran Bai and Sibin Deng and Ying Chen},
  title         = {{FastVR}: Efficient Streaming Video Restoration with One-Step Diffusion},
  year          = {2026},
  eprint        = {2609.36757},
  archivePrefix = {arXiv},
  primaryClass  = {cs.CV},
  url           = {https://arxiv.org/abs/2609.36757}
}

@article{ding2020dists,
  author  = {Keyan Ding and Kede Ma and Shiqi Wang and Eero P. Simoncelli},
  title   = {Image Quality Assessment: Unifying Structure and Texture Similarity},
  journal = {IEEE Transactions on Pattern Analysis and Machine Intelligence},
  year    = {2020},
  doi     = {10.1109/TPAMI.2020.3045810}
}

@inproceedings{wang2019edvr,
  author    = {Xintao Wang and Kelvin C. K. Chan and Ke Yu and Chao Dong and Chen Change Loy},
  title     = {{EDVR}: Video Restoration with Enhanced Deformable Convolutional Networks},
  booktitle = {Proceedings of the IEEE/CVF Conference on Computer Vision and Pattern Recognition Workshops},
  year      = {2019},
  doi       = {10.1109/CVPRW.2019.00247}
}

@inproceedings{chan2021basicvsr,
  author    = {Kelvin C. K. Chan and Xintao Wang and Ke Yu and Chao Dong and Chen Change Loy},
  title     = {{BasicVSR}: The Search for Essential Components in Video Super-Resolution and Beyond},
  booktitle = {Proceedings of the IEEE/CVF Conference on Computer Vision and Pattern Recognition},
  year      = {2021},
  doi       = {10.1109/CVPR46437.2021.00491}
}

@inproceedings{chan2022realbasic,
  author    = {Kelvin C. K. Chan and Shangchen Zhou and Xiangyu Xu and Chen Change Loy},
  title     = {Investigating Tradeoffs in Real-World Video Super-Resolution},
  booktitle = {Proceedings of the IEEE/CVF Conference on Computer Vision and Pattern Recognition},
  year      = {2022},
  doi       = {10.1109/CVPR52688.2022.00587}
}

@inproceedings{tian2020tdan,
  author    = {Yapeng Tian and Yulun Zhang and Yun Fu and Chenliang Xu},
  title     = {{TDAN}: Temporally-Deformable Alignment Network for Video Super-Resolution},
  booktitle = {Proceedings of the IEEE/CVF Conference on Computer Vision and Pattern Recognition},
  year      = {2020},
  doi       = {10.1109/CVPR42600.2020.00342}
}

@inproceedings{zhang2024realviformer,
  author    = {Yuehan Zhang and Angela Yao},
  title     = {{RealViformer}: Investigating Attention for Real-World Video Super-Resolution},
  booktitle = {Computer Vision -- ECCV 2024},
  year      = {2024},
  doi       = {10.1007/978-3-031-73397-0_24}
}

@inproceedings{yang2021gpen,
  author    = {Tao Yang and Peiran Ren and Xuansong Xie and Lei Zhang},
  title     = {GAN Prior Embedded Network for Blind Face Restoration in the Wild},
  booktitle = {Proceedings of the IEEE/CVF Conference on Computer Vision and Pattern Recognition},
  year      = {2021},
  doi       = {10.1109/CVPR46437.2021.00073}
}

@inproceedings{wang2021gfpgan,
  author    = {Xintao Wang and Yu Li and Honglun Zhang and Ying Shan},
  title     = {Towards Real-World Blind Face Restoration with Generative Facial Prior},
  booktitle = {Proceedings of the IEEE/CVF Conference on Computer Vision and Pattern Recognition},
  year      = {2021},
  doi       = {10.1109/CVPR46437.2021.00905}
}

@inproceedings{zhou2022codeformer,
  author    = {Shangchen Zhou and Kelvin Chan and Chongyi Li and Chen Change Loy},
  title     = {Towards Robust Blind Face Restoration with Codebook Lookup Transformer},
  booktitle = {Advances in Neural Information Processing Systems},
  year      = {2022},
  doi       = {10.52202/068431-2218}
}

@article{chen2024faceprior,
  author  = {Xiaoxu Chen and Jingfan Tan and Tao Wang and Kaihao Zhang and Wenhan Luo and Xiaochun Cao},
  title   = {Toward Real-World Blind Face Restoration With Generative Diffusion Prior},
  journal = {IEEE Transactions on Circuits and Systems for Video Technology},
  year    = {2024},
  doi     = {10.1109/TCSVT.2024.3383659}
}

@article{wang2024stablesr,
  author  = {Jianyi Wang and Zongsheng Yue and Shangchen Zhou and Kelvin C. K. Chan and Chen Change Loy},
  title   = {Exploiting Diffusion Prior for Real-World Image Super-Resolution},
  journal = {International Journal of Computer Vision},
  year    = {2024},
  doi     = {10.1007/s11263-024-02168-7}
}

@incollection{lin2024diffbir,
  author    = {Xinqi Lin and Jingwen He and Ziyan Chen and Zhaoyang Lyu and Bo Dai and Fanghua Yu and Yu Qiao and Wanli Ouyang and Chao Dong},
  title     = {{DiffBIR}: Toward Blind Image Restoration with Generative Diffusion Prior},
  booktitle = {Computer Vision -- ECCV 2024},
  series    = {Lecture Notes in Computer Science},
  pages     = {430--448},
  year      = {2024},
  doi       = {10.1007/978-3-031-73202-7_25}
}

@article{chen2013niqe,
  author  = {A. Mittal and R. Soundararajan and A. C. Bovik},
  title   = {Making a ``Completely Blind'' Image Quality Analyzer},
  journal = {IEEE Signal Processing Letters},
  volume  = {20},
  number  = {3},
  pages   = {209--212},
  year    = {2013},
  doi     = {10.1109/LSP.2012.2227726}
}

@inproceedings{yang2022maniqa,
  author    = {Sidi Yang and Tianhe Wu and Shuwei Shi and Shanshan Lao and Yuan Gong and Mingdeng Cao and Jiahao Wang and Yujiu Yang},
  title     = {{MANIQA}: Multi-dimension Attention Network for No-Reference Image Quality Assessment},
  booktitle = {Proceedings of the IEEE/CVF Conference on Computer Vision and Pattern Recognition Workshops},
  year      = {2022},
  doi       = {10.1109/CVPRW56347.2022.00126}
}

@inproceedings{ke2021musiq,
  author    = {Junjie Ke and Qifei Wang and Yilin Wang and Peyman Milanfar and Feng Yang},
  title     = {{MUSIQ}: Multi-Scale Image Quality Transformer},
  booktitle = {Proceedings of the IEEE/CVF International Conference on Computer Vision},
  year      = {2021},
  doi       = {10.1109/ICCV48922.2021.00510}
}

@inproceedings{wang2023clipiqa,
  author    = {Jianyi Wang and Kelvin C. K. Chan and Chen Change Loy},
  title     = {Exploring {CLIP} for Assessing the Look and Feel of Images},
  booktitle = {Proceedings of the AAAI Conference on Artificial Intelligence},
  year      = {2023},
  doi       = {10.1609/aaai.v37i2.25353}
}

@inproceedings{zhang2018lpips,
  author    = {Richard Zhang and Phillip Isola and Alexei A. Efros and Eli Shechtman and Oliver Wang},
  title     = {The Unreasonable Effectiveness of Deep Features as a Perceptual Metric},
  booktitle = {Proceedings of the IEEE/CVF Conference on Computer Vision and Pattern Recognition},
  year      = {2018},
  doi       = {10.1109/CVPR.2018.00068}
}

@article{wang2004ssim,
  author  = {Zhou Wang and A. C. Bovik and H. R. Sheikh and E. P. Simoncelli},
  title   = {Image Quality Assessment: From Error Visibility to Structural Similarity},
  journal = {IEEE Transactions on Image Processing},
  volume  = {13},
  number  = {4},
  pages   = {600--612},
  year    = {2004},
  doi     = {10.1109/TIP.2003.819861}
}

@misc{zhuang2025flashvsr,
  author        = {Junhao Zhuang and Shi Guo and Xin Cai and Xiaohui Li and Yihao Liu and Chun Yuan and Tianfan Xue},
  title         = {{FlashVSR}: Towards Real-Time Diffusion-Based Streaming Video Super-Resolution},
  year          = {2025},
  eprint        = {2510.12747},
  archivePrefix = {arXiv},
  url           = {https://arxiv.org/abs/2510.12747}
}

@inproceedings{caballero2017vespcn,
  author    = {Jose Caballero and Christian Ledig and Andrew Aitken and Alejandro Acosta and Johannes Totz and Zehan Wang and Wenzhe Shi},
  title     = {Real-Time Video Super-Resolution with Spatio-Temporal Networks and Motion Compensation},
  booktitle = {Proceedings of the IEEE Conference on Computer Vision and Pattern Recognition},
  year      = {2017},
  doi       = {10.1109/CVPR.2017.304}
}

@article{kappeler2016vsr,
  author  = {Armin Kappeler and Seunghwan Yoo and Qiqin Dai and Aggelos K. Katsaggelos},
  title   = {Video Super-Resolution With Convolutional Neural Networks},
  journal = {IEEE Transactions on Computational Imaging},
  year    = {2016},
  doi     = {10.1109/TCI.2016.2532323}
}

@inproceedings{sajjadi2018frvsr,
  author    = {Mehdi S. M. Sajjadi and Raviteja Vemulapalli and Matthew Brown},
  title     = {Frame-Recurrent Video Super-Resolution},
  booktitle = {Proceedings of the IEEE/CVF Conference on Computer Vision and Pattern Recognition},
  year      = {2018},
  doi       = {10.1109/CVPR.2018.00693}
}

@article{xue2019toflow,
  author  = {Tianfan Xue and Baian Chen and Jiajun Wu and Donglai Wei and William T. Freeman},
  title   = {Video Enhancement with Task-Oriented Flow},
  journal = {International Journal of Computer Vision},
  year    = {2019},
  doi     = {10.1007/s11263-018-01144-2}
}

@inproceedings{haris2019rbpn,
  author    = {Muhammad Haris and Gregory Shakhnarovich and Norimichi Ukita},
  title     = {Recurrent Back-Projection Network for Video Super-Resolution},
  booktitle = {Proceedings of the IEEE/CVF Conference on Computer Vision and Pattern Recognition},
  year      = {2019},
  doi       = {10.1109/CVPR.2019.00402}
}

@inproceedings{xiang2020zooming,
  author    = {Xiaoyu Xiang and Yapeng Tian and Yulun Zhang and Yun Fu and Jan P. Allebach and Chenliang Xu},
  title     = {Zooming Slow-Mo: Fast and Accurate One-Stage Space-Time Video Super-Resolution},
  booktitle = {Proceedings of the IEEE/CVF Conference on Computer Vision and Pattern Recognition},
  year      = {2020},
  doi       = {10.1109/CVPR42600.2020.00343}
}

@inproceedings{wang2019spatialganloss,
  author    = {Xijun Wang and Alice Lucas and Santiago Lopez-Tapia and Xinyi Wu and Rafael Molina and Aggelos K. Katsaggelos},
  title     = {Spatially Adaptive Losses for Video Super-Resolution with {GANs}},
  booktitle = {Proceedings of the IEEE International Conference on Acoustics, Speech and Signal Processing},
  year      = {2019},
  doi       = {10.1109/ICASSP.2019.8682742}
}

@article{chu2020tecogan,
  author  = {Mengyu Chu and You Xie and Jonas Mayer and Laura Leal-Taix{\'e} and Nils Thuerey},
  title   = {Learning Temporal Coherence via Self-Supervision for {GAN}-Based Video Generation},
  journal = {ACM Transactions on Graphics},
  volume  = {39},
  number  = {4},
  year    = {2020},
  doi     = {10.1145/3386569.3392457}
}

@inproceedings{chen2024sateco,
  author    = {Zhikai Chen and Fuchen Long and Zhaofan Qiu and Ting Yao and Wengang Zhou and Jiebo Luo and Tao Mei},
  title     = {Learning Spatial Adaptation and Temporal Coherence in Diffusion Models for Video Super-Resolution},
  booktitle = {Proceedings of the IEEE/CVF Conference on Computer Vision and Pattern Recognition},
  year      = {2024},
  doi       = {10.1109/CVPR52733.2024.00882}
}

@article{liu2025vsrdiff,
  author  = {Linlin Liu and Lele Niu and Jun Tang and Yong Ding},
  title   = {{VSRDiff}: Learning Inter-Frame Temporal Coherence in Diffusion Model for Video Super-Resolution},
  journal = {IEEE Access},
  volume  = {13},
  pages   = {11447--11462},
  year    = {2025},
  doi     = {10.1109/ACCESS.2025.3529758}
}

@incollection{li2020mucan,
  author    = {Wenbo Li and Xin Tao and Taian Guo and Lu Qi and Jiangbo Lu and Jiaya Jia},
  title     = {{MuCAN}: Multi-Correspondence Aggregation Network for Video Super-Resolution},
  booktitle = {Computer Vision -- ECCV 2020},
  series    = {Lecture Notes in Computer Science},
  year      = {2020},
  doi       = {10.1007/978-3-030-58607-2_20}
}

@incollection{isobe2020rsdn,
  author    = {Takashi Isobe and Xu Jia and Shuhang Gu and Songjiang Li and Shengjin Wang and Qi Tian},
  title     = {Video Super-Resolution with Recurrent Structure-Detail Network},
  booktitle = {Computer Vision -- ECCV 2020},
  series    = {Lecture Notes in Computer Science},
  year      = {2020},
  doi       = {10.1007/978-3-030-58610-2_38}
}

@inproceedings{fuoli2019rlsp,
  author    = {Dario Fuoli and Shuhang Gu and Radu Timofte},
  title     = {Efficient Video Super-Resolution through Recurrent Latent Space Propagation},
  booktitle = {Proceedings of the IEEE/CVF International Conference on Computer Vision Workshops},
  year      = {2019},
  doi       = {10.1109/ICCVW.2019.00431}
}

@inproceedings{xiao2021spacedistill,
  author    = {Zeyu Xiao and Xueyang Fu and Jie Huang and Zhen Cheng and Zhiwei Xiong},
  title     = {Space-Time Distillation for Video Super-Resolution},
  booktitle = {Proceedings of the IEEE/CVF Conference on Computer Vision and Pattern Recognition},
  year      = {2021},
  doi       = {10.1109/CVPR46437.2021.00215}
}

@inproceedings{xiao2020temporalprofiles,
  author    = {Zeyu Xiao and Zhiwei Xiong and Xueyang Fu and Dong Liu and Zheng-Jun Zha},
  title     = {Space-Time Video Super-Resolution Using Temporal Profiles},
  booktitle = {Proceedings of the 28th ACM International Conference on Multimedia},
  year      = {2020},
  doi       = {10.1145/3394171.3413667}
}

@inproceedings{xu2021tmn,
  author    = {Gang Xu and Jun Xu and Zhen Li and Liang Wang and Xing Sun and Ming-Ming Cheng},
  title     = {Temporal Modulation Network for Controllable Space-Time Video Super-Resolution},
  booktitle = {Proceedings of the IEEE/CVF Conference on Computer Vision and Pattern Recognition},
  year      = {2021},
  doi       = {10.1109/CVPR46437.2021.00632}
}

@inproceedings{geng2022rstt,
  author    = {Zhicheng Geng and Luming Liang and Tianyu Ding and Ilya Zharkov},
  title     = {{RSTT}: Real-Time Spatial Temporal Transformer for Space-Time Video Super-Resolution},
  booktitle = {Proceedings of the IEEE/CVF Conference on Computer Vision and Pattern Recognition},
  year      = {2022},
  doi       = {10.1109/CVPR52688.2022.01692}
}

@inproceedings{nah2019ntire,
  author    = {Seungjun Nah and Sungyong Baik and Seokil Hong and Gyeongsik Moon and Sanghyun Son and Radu Timofte and Kyoung Mu Lee},
  title     = {{NTIRE} 2019 Challenge on Video Deblurring and Super-Resolution: Dataset and Study},
  booktitle = {Proceedings of the IEEE/CVF Conference on Computer Vision and Pattern Recognition Workshops},
  year      = {2019},
  doi       = {10.1109/CVPRW.2019.00251}
}

@inproceedings{chen2025dove,
  author    = {Zheng Chen and Zichen Zou and Kewei Zhang and Xiongfei Su and Xin Yuan and Yong Guo and Yulun Zhang},
  title     = {{DOVE}: Efficient One-Step Diffusion Model for Real-World Video Super-Resolution},
  booktitle = {Advances in Neural Information Processing Systems 38},
  year      = {2025},
  doi       = {10.52202/085713-2855}
}

@inproceedings{du2025patchvsr,
  author    = {Shian Du and Menghan Xia and Chang Liu and Xintao Wang and Jing Wang and Pengfei Wan and Di Zhang and Xiangyang Ji},
  title     = {{PatchVSR}: Breaking Video Diffusion Resolution Limits with Patch-wise Video Super-Resolution},
  booktitle = {Proceedings of the IEEE/CVF Conference on Computer Vision and Pattern Recognition},
  year      = {2025},
  doi       = {10.1109/CVPR52734.2025.01658}
}

@article{zhang2025stvson,
  author  = {Yuantong Zhang and Hanyou Zheng and Daiqin Yang and Zhenzhong Chen and Haichuan Ma and Wenpeng Ding},
  title   = {Space-Time Video Super-Resolution With Neural Operator},
  journal = {IEEE Transactions on Image Processing},
  year    = {2025},
  doi     = {10.1109/TIP.2025.3616609}
}

@article{huang2018bidirectional,
  author  = {Yan Huang and Wei Wang and Liang Wang},
  title   = {Video Super-Resolution via Bidirectional Recurrent Convolutional Networks},
  journal = {IEEE Transactions on Pattern Analysis and Machine Intelligence},
  year    = {2018},
  doi     = {10.1109/TPAMI.2017.2701380}
}

@inproceedings{liao2015draftensemble,
  author    = {Renjie Liao and Xin Tao and Ruiyu Li and Ziyang Ma and Jiaya Jia},
  title     = {Video Super-Resolution via Deep Draft-Ensemble Learning},
  booktitle = {Proceedings of the IEEE International Conference on Computer Vision},
  year      = {2015},
  doi       = {10.1109/ICCV.2015.68}
}
}
\end{document}